\documentclass[10pt,twocolumn,letterpaper]{article}
\usepackage{makecell}
\usepackage{cvpr}              
\usepackage{times}
\usepackage{colortbl}
\usepackage{epsfig}
\usepackage{graphicx}
\usepackage{caption}
\usepackage{amsmath}
\usepackage{amssymb}
\usepackage{makecell}
\usepackage{booktabs}
\usepackage{multirow}
\usepackage{enumitem}
\usepackage{diagbox} 
\usepackage{array} 
\definecolor{cvprblue}{rgb}{0.21,0.49,0.74}
\usepackage[pagebackref,breaklinks,colorlinks,allcolors=cvprblue]{hyperref}

\def\confName{CVPR}
\def\confYear{2027}

\title{NaviCraft: Scaling Generalizable 3D Scene Editing in Native 3D Latent Space}

\author{
	Yecong Wan\textsuperscript{1} \quad
	Fan Li\textsuperscript{2} \quad
	Mingwen Shao\textsuperscript{3}\quad
	Wangmeng Zuo\textsuperscript{1,*}\\[4pt]
{\small
	\textsuperscript{1}Harbin Institute of Technology \quad
	\textsuperscript{2}Huawei Noah's Ark Lab \quad
	\textsuperscript{3}Shenzhen University of Advanced Technology
}
}

\begin{document}
	\twocolumn[{%
		\renewcommand\twocolumn[1][]{#1}%
		\maketitle 
		\vspace{-23pt}
		\begin{center}
			\centering 
			\includegraphics[width=\textwidth]{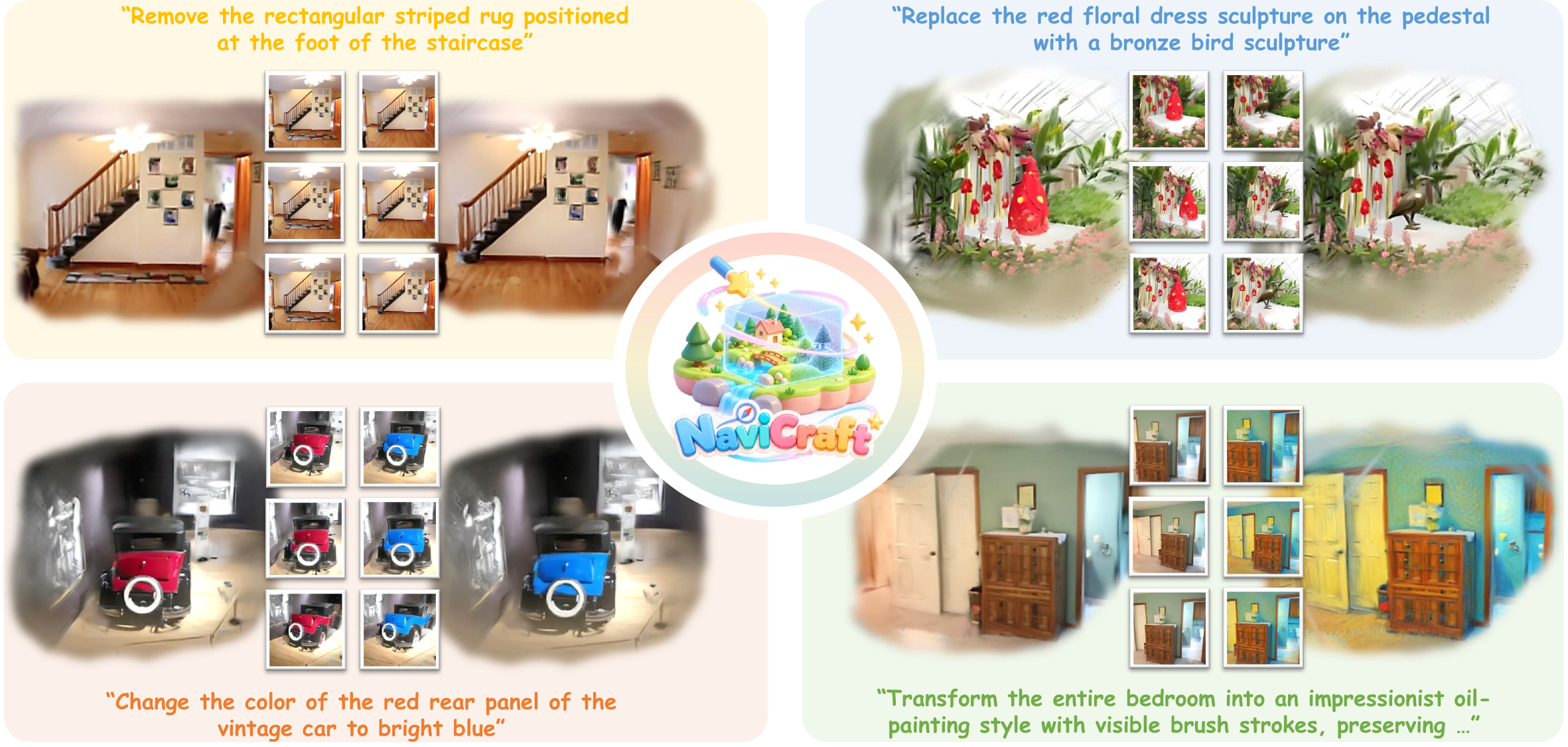}
			\vspace{-18pt}
			\captionof{figure}{We present \textbf{NaviCraft}, a generalizable 3D scene editing framework that enables direct text-guided manipulation in the native 3D latent space. NaviCraft achieves precise 3D-grounded instruction following and high-quality scene editing, demonstrating impressive geometric integrity and cross-view appearance consistency across diverse editing scenarios. }
			\label{figure0}
		\end{center}%
	}]
\maketitle
\begingroup
\renewcommand{\thefootnote}{\fnsymbol{footnote}}
\footnotetext[1]{Corresponding author.}
\endgroup
\begin{abstract} 
	In this work, we propose \textbf{NaviCraft}, a generalizable 3D scene editing framework that performs direct scene manipulation in the native 3D latent space. In contrast to existing approaches that typically rely on images or videos as intermediate representations, making it inherently difficult to preserve consistency across viewpoints, NaviCraft operates directly on the underlying 3D representation, enabling more coherent editing with improved instruction fidelity and geometric consistency. In particular, we introduce NaviVAE, a dedicated variational autoencoder that consolidates arbitrary unposed views into a compact native 3D latent representation, further enriched by semantic feature distillation to facilitate subsequent generative modeling. Building upon this representation, NaviCraft adapts a pre-trained diffusion transformer through dedicated mapping modules and flow matching to directly perform text-guided 3D scene editing in the native 3D latent space. We further devise a progressive four-stage training strategy that successively aligns textual semantics with native 3D representations, enables text-guided native 3D manipulation, and refines editing capabilities through reinforcement learning. To facilitate this paradigm, we construct NaviEdit-1M, a large-scale dataset comprising 1M high-quality cross-view-consistent editing samples, along with NaviEdit-Bench for benchmarking scalable 3D editing models. Extensive experiments substantiate the superiority of NaviCraft, demonstrating its effectiveness in achieving precise edits, strong cross-view consistency, and generalization across diverse scenes. Project Page: \url{https://yecongwan.github.io/NaviCraft/}.
\end{abstract}

\vspace{-12pt}
\section{Introduction}
\vspace{-3pt}
\begin{figure}[t]
	\begin{center}
		\includegraphics[width=\linewidth]{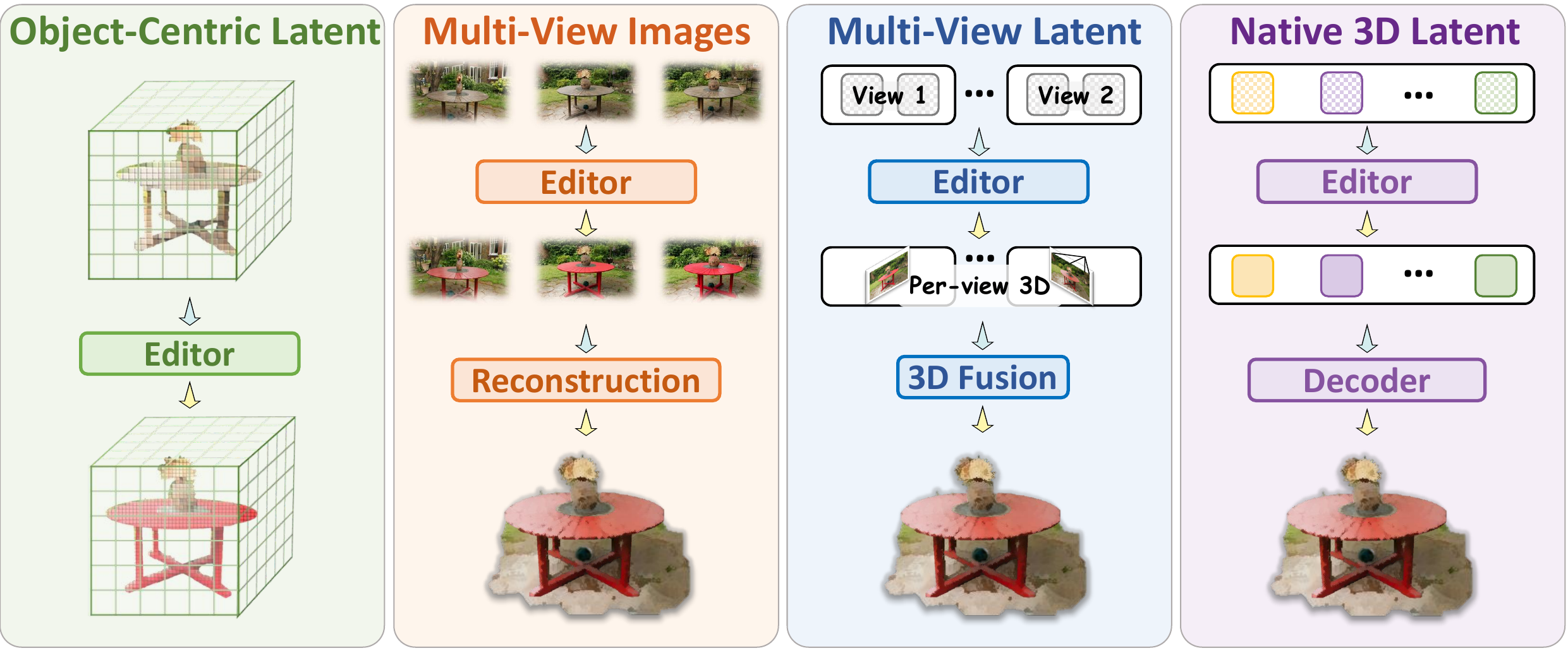}
	\end{center}
	\vspace{-12pt}
	\caption{\textbf{Overview of generalizable 3D editing paradigms.} (a) Object-centric latent editing based on structured 3D representations; (b) multi-view image editing followed by 3D reconstruction; (c) multi-view latent editing requiring per-view 3D prediction and subsequent fusion; and (d) our proposed native 3D latent editing paradigm. In contrast to existing approaches, our approach directly manipulates a unified native 3D scene latent, enabling coherent 3D scene editing without intermediate operations.}
	\label{figure1}
	\vspace{-10pt}
\end{figure}

Text-guided 3D scene editing provides an intuitive interface for 3D content creation, with broad applications in virtual environments \cite{madhavaram2025towards}, game design \cite{xu2024sketch2scene}, and digital twins \cite{melnik2025digital}. Despite substantial progress in 3D representations and reconstruction \cite{jiang2025anysplat,fan2024lightgaussian,tokengs2026,min2024epipolar,an2025c3g}, achieving coherent and reliable scene editing remains challenging, as modifications must faithfully follow user intent while preserving the underlying geometry and maintaining cross-view consistency.

Early approaches \cite{haque2023instruct,wu2024gaussctrl,wang2022clip,wang2023nerf,wang2024view,zhuang2023dreameditor} typically rely on iterative 2D-3D optimization to transfer image-space edits into 3D representations while mitigating cross-view inconsistencies. However, such iterative procedures incur substantial computational overhead and limit scalability across diverse editing tasks. 

To enable more direct manipulation, several methods \cite{bar2025editp23,chen2024shap,li2025cmd,qi2024tailor3d,ye2025nano3d} explore editing in 3D latent spaces (Fig.~\ref{figure1}(a)). Nevertheless, these approaches primarily target object-centric assets, limiting their applicability to complex, real-world scenes.
Recent scene-level editing methods instead operate in image or video spaces \cite{chen2026omni,liu2025edit3r,zhao2025tinker} (Fig.~\ref{figure1}(b)). Although more flexible, they rely on 2D representations as intermediate editing spaces, making it difficult to maintain geometric and appearance consistency across views. Meanwhile, advances in 3D latent generation \cite{gao2026oneworld,gao2026pixworld,yang2025prometheus,lu2026gae} have inspired methods that perform editing in multi-view latent spaces \cite{zhu2026vggt,zhu2026jointedit3d,parelli20263d} (Fig.~\ref{figure1}(c)). Despite operating in latent space, these methods primarily encode features extracted from multiple views, with latent tokens retaining view-dependent information rather than representing the underlying 3D scene in a unified native space. Consequently, scene editing still requires coordinating changes across view-dependent features, making coherent 3D transformations challenging and leaving cross-view consistency insufficiently addressed. Moreover, most existing methods \cite{chen2026omni,liu2025edit3r,zhu2026jointedit3d} rely on 2D editing models \cite{wu2025qwen,brooks2023instructpix2pix} to perform edits or provide editing references, leaving generalizable native 3D scene editing largely unexplored.

To address the aforementioned challenges, we propose \textbf{NaviCraft}, a novel generalizable 3D editing framework that enables coherent scene manipulation directly in the native 3D latent space. Specifically, we introduce NaviVAE to consolidate arbitrary unposed views into a unified native 3D latent representation, further enriched by DINOv2 \cite{oquab2023dinov2} semantic feature distillation to facilitate subsequent generative modeling. Building upon this representation, NaviCraft adapts a pre-trained image diffusion transformer through dedicated mapping modules and flow matching to directly model text-guided transformations between 3D scene latents, circumventing the cross-view inconsistencies introduced by view-wise operations. Furthermore, we devise a progressive four-stage training strategy that successively align textual semantics with native 3D representations, enable text-guided native 3D manipulation, and refine editing capabilities through reinforcement learning.

To further facilitate this paradigm, we construct NaviEdit-1M, a large-scale 3D editing dataset comprising 1M high-quality, multi-view-consistent editing samples with detailed editing instructions. Furthermore, we introduce NaviEdit-Bench, comprising 200 multi-view scenes with corresponding editing instructions, to systematically evaluate generalizable 3D scene editing. Comprehensive experiments substantiate the effectiveness and superiority of NaviCraft in achieving accurate, coherent, and generalizable 3D scene editing across diverse real-world scenarios.

In conclusion, the main contributions are as follows:
\begin{itemize}[noitemsep]
	\item We propose NaviCraft, a novel native 3D editing framework that enables coherent and generalizable 3D scene manipulation without relying on intermediate image, video, or multi-view representations.
	
	\item We introduce NaviVAE, a dedicated native 3D variational autoencoder that consolidates arbitrary unposed views into a compact and semantically enriched latent space, enabling direct reconstruction of 3D representations.

	\item  We construct NaviEdit-1M, a dataset comprising 1M multi-view-consistent scene-editing samples, along with NaviEdit-Bench for systematically benchmarking generalizable 3D scene editing.
	
	\item Extensive experiments demonstrate the superiority of NaviCraft over existing approaches, achieving more accurate edits, stronger cross-view consistency, and better generalization across diverse real-world scenes.
\end{itemize}
\vspace{1pt}

\begin{figure*}[t]
	\begin{center}
		\includegraphics[width=\linewidth]{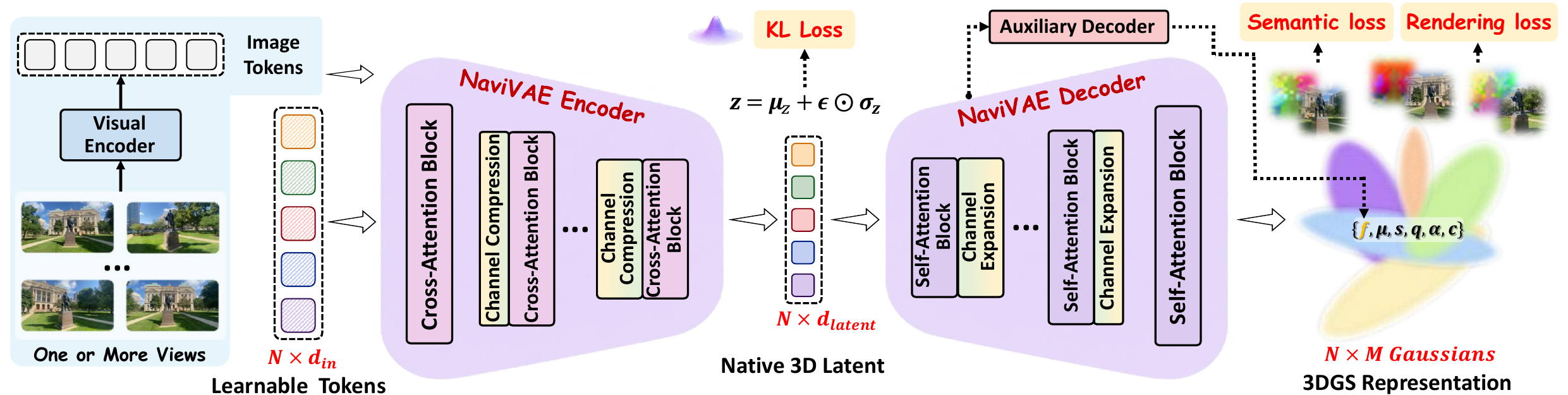}
	\end{center}
	\vspace{-12pt}
	\caption{\textbf{Overall framework of NaviVAE.} Given one or more unposed images of a 3D scene, a pre-trained visual encoder first extracts image features, which are aggregated by learnable tokens through cross-attention blocks into a unified native 3D latent representation. Subsequently, the latent representation is sampled via VAE reparameterization and decoded into $N \times M$ Gaussian primitives. }
	\label{figure2}
	\vspace{-10pt}
\end{figure*}

\section{Related Work}
\noindent\textbf{3D Scene Editing.} Traditional 3D editing frameworks \cite{haque2023instruct,wu2024gaussctrl,wang2022clip,wang2023nerf,wang2024view,zhuang2023dreameditor} typically employ SDS-based optimization or iterative dataset updating to transfer image edits into 3D representations, leading to substantial computational overhead and hindering their practicality for interactive editing.
To bridge this gap, a series of works \cite{liyi2026omni,zhao2025tinker,liu2025edit3r,hu2026trace} have explored performing editing directly on rendered multi-view images, either by leveraging the temporal consistency of video generation priors \cite{chen2024dge,qu2025editcast3d,zhang2025v2edit} or through latent-space optimization \cite{pan2025diga3d,zheng2026pro3d,salimi2025geometry,lee2025editsplat}.
Despite their improved efficiency, these approaches remain predominantly 2D-centric, relying on image-space features or rendering-based supervision to drive 3D modifications. Such a design often introduces geometric ambiguities and limits the preservation of spatial consistency in complex scenes. More recently, methods in \cite{bar2025editp23,chen2024shap,li2025cmd,qi2024tailor3d,ye2025nano3d} have explored learning editing transformations directly within the latent spaces of 3D representations.
Nevertheless, these approaches typically assume object-centric input views and primarily focus on background-free 3D objects, limiting their applicability to real-world, scene-level editing.
In contrast to existing methods, we enable generalizable scene-level editing by learning a unified native 3D latent representation and directly manipulating it under textual guidance.

\noindent\textbf{3D Representations for Generation.}
Learning compact and expressive 3D representations is fundamental to efficient generative modeling.
Early approaches \cite{zhang2024gaussiancube,lan2025gaussiananything,xiang2025structured} primarily relied on structured 3D representations, such as voxel grids and point-based latents, within bounded, object-centric spaces, limiting their scalability to complex real-world scenes.
To extend generative modeling to scene-level settings, subsequent works \cite{yang2025prometheus,lin2025diffsplat,gao2026oneworld,lu2026gae} have explored multi-view RGB-D, Gaussian-grid, and geometry-aware latent representations.
Despite improved 3D awareness, these representations remain tied to view-aligned features or multi-view structures, rather than learning a truly native scene representation.
More recently, SceneTok \cite{asim2026scenetok} and 3DRAE \cite{wei2026any} have explored compact unified scene representations for generative modeling.
Nevertheless, they rely on view-conditioned decoding rather than directly producing explicit 3D primitives, making fine-grained scene manipulation less straightforward.
Although Can3Tok~\cite{gao2025can3tok} explores native latent modeling of 3D Gaussians, its reliance on per-scene 3DGS optimization and lack of explicit semantic grounding limit its applicability to semantics-aware 3D manipulation.
In contrast, we introduce a semantically enriched native 3D latent representation that unifies arbitrary unposed views into a coherent scene representation directly decodable into 3D Gaussians, enabling spatially grounded and consistent scene editing.


\section{Methodology}

The core idea of our approach is to perform coherent 3D scene editing directly in the native 3D latent space, circumventing the cross-view inconsistencies that may arise from multi-view based methods.
To realize this paradigm, we first introduce NaviVAE to establish a compact and semantic-aware native 3D latent space, then develop NaviCraft to perform text-guided scene manipulation directly within this space, and finally construct NaviEdit-1M to provide large-scale training supervision.

\subsection{Native 3D Latent Representation}
A key prerequisite for this framework is a compact and expressive 3D representation that captures scene geometry, appearance, and semantic information from arbitrary unposed views. To this end, we introduce a dedicated native 3D latent space that encodes arbitrary views into a unified latent space, from which the scene can be directly decoded into its 3D Gaussian representation.
The diagram of our proposed NaviVAE model is illustrated in Fig. \ref{figure2}.

\noindent\textbf{NaviVAE.} Given one or more unposed images ${I_v}_{v=1}^{V}$ of a single 3D scene, where $I_v \in \mathbb{R}^{H \times W \times 3}$, NaviVAE aims to encode these observations into a native 3D latent representation of the underlying scene. Specifically, we first extract visual features using a pre-trained visual encoder $\mathcal{E}(\cdot)$, yielding flattened image tokens
$\mathbf{T}_{image} \in \mathbb{R}^{T \times d_{in}}$ of the input views, where $d_{in}=1024$ aligned with adapted VGGT visual encoder \cite{wang2025vggt}.
Drawing inspiration from recent literature \cite{tokengs2026,an2025c3g}, we adopt a learnable token-based paradigm to aggregate multi-view image features into a unified native 3D latent space. With a set of $N$ learnable query
tokens $\mathbf{T}_{learnable} \in \mathbb{R}^{N \times d_{in}}$, they are responsible for learning to aggregate
relevant information from the extracted multi-view features
$\mathbf{T}_{image}$ to form a native 3D representation, where each token is equipped with a learnable positional embedding to facilitate structured feature aggregation. The NaviVAE encoder then applies a stack of cross-attention Transformer blocks, each comprising cross-attention to the image tokens $\mathbf{T}_{image}$, self-attention among the learnable latent tokens, and a token-wise MLP. Meanwhile, interleaved linear layers progressively compress the token feature dimension from $d_{in}$ to $d_{latent}$ i.e., 32.
The resulting latent features are further projected into the mean and log-variance of the latent distribution. 
\begin{equation}
	\setlength{\abovedisplayskip}{2pt}
	\setlength{\belowdisplayskip}{2pt}
	\begin{aligned}
		(\boldsymbol{\mu}_z,\log\boldsymbol{\sigma}_z^2)
		&=
		\operatorname{Enc}_{\theta}
		\left(
		\mathbf{T}_{learnable},
		\mathbf{T}_{image}
		\right).
	\end{aligned}
\end{equation}
Such a design elegantly consolidates discrete multi-view image features into a unified latent representation of the underlying 3D scene, thereby enabling direct training of native 3D scene editing models.

The predicted mean and log-variance parameterize a Gaussian posterior distribution, from which the native 3D latent representation $\mathbf{z}$ is sampled using the VAE reparameterization trick \cite{kingma2013auto}:
\begin{equation}
	\setlength{\abovedisplayskip}{2pt}
	\setlength{\belowdisplayskip}{2pt}
	\mathbf{z}
	=
	\boldsymbol{\mu}_z
	+
	\boldsymbol{\epsilon}
	\odot
	\exp\left(
	0.5 \log \boldsymbol{\sigma}_z^{2}
	\right),
\end{equation}
where $\boldsymbol{\epsilon} \sim \mathcal{N}(\mathbf{0}, \mathbf{I})$ is sampled from a standard normal distribution.

The NaviVAE decoder takes latent samples $\mathbf{z}$ and reconstructs the 3D Gaussian representation through a stack of self-attention ViT blocks. Linear layers serve as channel expansion modules, progressively projecting the latent features from $\mathbf{z} \in \mathbb{R}^{N\times d_{latent}}$ to $\mathbf{T}_{output} \in \mathbb{R}^{N\times (M \times 14)}$.
\begin{equation}
	\setlength{\abovedisplayskip}{2pt}
	\setlength{\belowdisplayskip}{2pt}
	\mathbf{T}_{output}
	=
	\operatorname{Dec}_{\phi}
	\left(\mathbf{z}\right)
	\in \mathbb{R}^{N \times (M \times 14)}.
\end{equation}
The output is organized into $M$ Gaussian parameter vectors per token, yielding {\small $G\!=\!N\!M$} Gaussian primitives in total:
\begin{equation}
	\setlength{\abovedisplayskip}{2pt}
	\setlength{\belowdisplayskip}{2pt}
	\mathcal{G} = \{(\boldsymbol{\mu}^{(g)}, \alpha^{(g)}, \boldsymbol{q}^{(g)}, \boldsymbol{s}^{(g)}, \boldsymbol{c}^{(g)})\}_{g=1}^G,
\end{equation}
where each Gaussian is parameterized by its mean position $\boldsymbol{\mu} \in \mathbb{R}^3$, an opacity value $\alpha \in \mathbb{R}^+$, a rotation quaternion $\boldsymbol{q} \in \mathbb{R}^4$, an anisotropic scaling factor $\boldsymbol{s} \in \mathbb{R}^3$, and a color embedding $\boldsymbol{c} \in \mathbb{R}^{3}$ represented via SH coefficients.

To further equip the native 3D latent space with spatially grounded semantic information, we introduce an auxiliary feature decoder $\operatorname{Dec}^{\mathrm{feat}}_{\psi}$ that takes the decoder hidden state $\mathbf{H}_{dec}$ as input and predicts a low-dimensional semantic feature for each Gaussian primitive:
\begin{equation}
	\setlength{\abovedisplayskip}{2pt}
	\setlength{\belowdisplayskip}{2pt}
	\mathbf{T}_{feat}
	=
	\operatorname{Dec}^{\mathrm{feat}}_{\psi}
	\left(\mathbf{H}_{dec}\right)
	\in
	\mathbb{R}^{N \times (M \times d_f)},
\end{equation}
where $d_f$ denotes the dimensionality of the low-dimensional semantic features. The output comprises $M$ per-Gaussian feature vectors for each latent token, yielding $\{\mathbf{f}^{(g)}\}_{g=1}^{G}$, where $\mathbf{f}^{(g)} \in \mathbb{R}^{d_f}$. Each feature is associated with the corresponding Gaussian primitive generated by the main decoder, allowing geometric and semantic attributes to share the same Gaussian representation.

\noindent\textbf{Joint Reconstruction and Semantic Supervision.}
For reconstruction supervision, we combine the mean squared error loss $\mathcal{L}_{\text{MSE}}$ and perceptual loss $\mathcal{L}_{\text{LPIPS}}$ between the rendered images $\{\hat{R}_v\}_{v=1}^{V_R}$ and their corresponding ground-truths $\{R_v\}_{v=1}^{V_R}$, covering both input and novel views:
\begin{equation}
	\setlength{\abovedisplayskip}{2pt}
	\setlength{\belowdisplayskip}{2pt}
	\mathcal{L}_{\text{render}}
	=
	\mathcal{L}_{\text{MSE}}
	+
	\lambda_{\text{LPIPS}}\mathcal{L}_{\text{LPIPS}},
\end{equation}
where $\lambda_{\text{LPIPS}}=0.05$ controls the contribution of the perceptual loss. Following the standard VAE formulation~\cite{kingma2013auto}, we further regularize the latent distribution toward the standard Gaussian prior $\mathcal{N}(\mathbf{0},\mathbf{I})$ using the KL divergence $\mathcal{L}_{\text{KL}}$, encouraging a well-structured latent space that facilitates subsequent generative modeling.

To further enrich the semantic information encoded in the native 3D latent space, we introduce a feature-rendering supervision objective using a frozen DINOv2~\cite{oquab2023dinov2} encoder $\mathcal{E}_{\mathrm{DINO}}$. Specifically, we extract spatial semantic features from each ground-truth view $R_v$:
\begin{equation}
	\setlength{\abovedisplayskip}{2pt}
	\setlength{\belowdisplayskip}{2pt}
	\mathbf{F}^{D}_v
	=
	\mathcal{E}_{\mathrm{DINO}}(R_v)
	\in
	\mathbb{R}^{H_D \times W_D \times d_D},
\end{equation}
where $H_D$, $W_D$, and $d_D$ denote the spatial dimensions and channel dimension of the DINOv2 feature map, respectively. The low-dimensional per-Gaussian features are rasterized using the corresponding Gaussian geometry to obtain a rendered feature map $\tilde{\mathbf{F}}_v$. A lightweight MLP then maps the rendered features to the DINOv2 feature dimension, yielding $\hat{\mathbf{F}}_v$. We minimize the cosine distance between the rendered and reference features:
\begin{equation}
	\setlength{\abovedisplayskip}{2pt}
	\setlength{\belowdisplayskip}{2pt}
	\mathcal{L}_{\text{sem}}
	=
	1-
	\frac{1}{V_R}
	\sum_{v=1}^{V_R}
	\operatorname{cos}
	\left(
	\hat{\mathbf{F}}_v,
	\mathbf{F}^{D}_v
	\right),
\end{equation}
where $\operatorname{cos}(\cdot,\cdot)$ denotes the spatially averaged cosine similarity between corresponding feature vectors.

The overall training objective can be formulated as
\begin{equation}
	\setlength{\abovedisplayskip}{2pt}
	\setlength{\belowdisplayskip}{2pt}
	\mathcal{L}_{\text{VAE}}
	=
	\mathcal{L}_{\text{render}}
	+
	\lambda_{\text{KL}}\mathcal{L}_{\text{KL}}
	+
	\lambda_{\text{sem}}\mathcal{L}_{\text{sem}},
\end{equation}
where $\lambda_{\text{KL}}=1\times10^{-4}$ and $\lambda_{\text{sem}}=1\times10^{-2}$ control the strength of KL regularization and semantic supervision.

\begin{figure*}[t]
	\begin{center}
		\includegraphics[width=\linewidth]{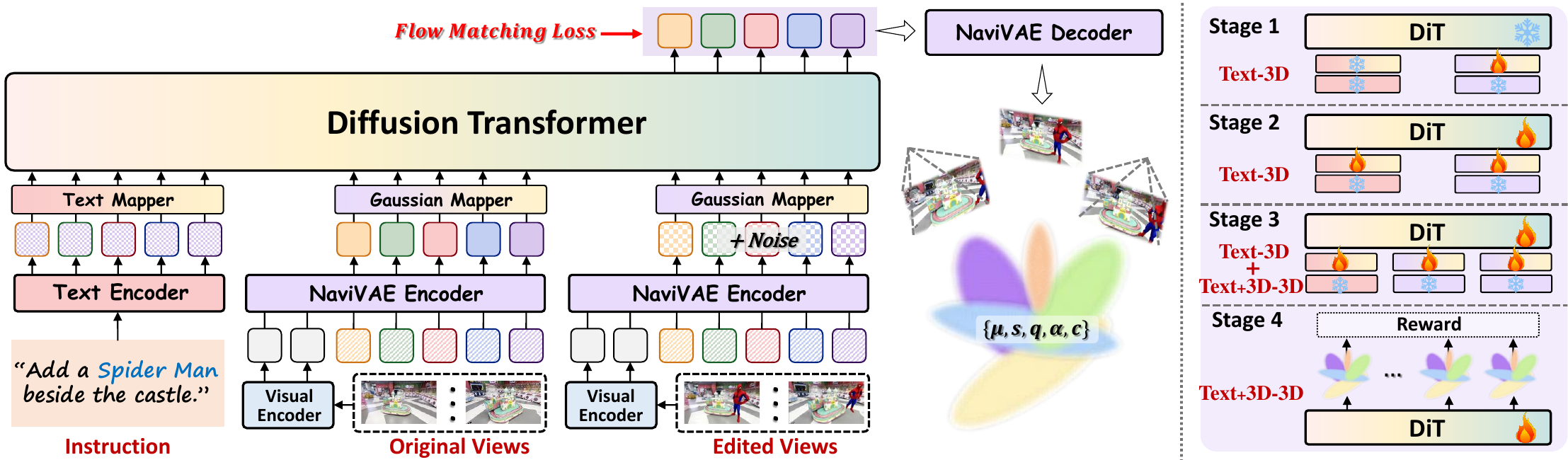}
	\end{center}
	\vspace{-12pt}
	\caption{\textbf{Overall framework of NaviCraft.} \textbf{Left:} Given an original 3D scene and an editing instruction, NaviCraft leverages Text and Gaussian Mappers to project textual features and native 3D latents into a unified DiT feature space. The DiT learns to predict the target 3D latent under a flow-matching objective, which is subsequently decoded into a 3D Gaussian representation. \textbf{Right:} Our four-stage training strategy consists of (1) mapper adaptation; (2) modality alignment; (3) joint generation and editing; and (4) reinforcement learning.}
	
	\label{figure3}
	\vspace{-10pt}
\end{figure*}

\subsection{Native 3D Editing Model}
With the proposed NaviVAE mapping arbitrary multi-view observations into a compact native 3D latent space, we further introduce NaviCraft, a generative framework that directly manipulates 3D scenes in this shared native representation. The overall framework and training scheme are illustrated in Fig.~\ref{figure3}.

\noindent\textbf{NaviCraft.}
We build NaviCraft upon a pre-trained FLUX.2-Klein diffusion transformer (DiT)~\cite{flux-2-2025}, equipped with a Text Mapper and a Gaussian Mapper to bridge textual semantics and native 3D latents with the transformer feature space. Given a textual instruction $c$, we employ a pre-trained text encoder $\mathcal{E}_{T}$, i.e., Qwen3~\cite{yang2025qwen3}, to extract text features, which are subsequently projected by the Text Mapper $\mathcal{M}_{T}$. The text encoder and Text Mapper are inherited from FLUX.2-Klein for better initialization. Meanwhile, the pre-trained NaviVAE encodes the original and edited multi-view observations into native 3D latents $\mathbf{z}_{\mathrm{src}},\mathbf{z}_{\mathrm{tgt}}\in\mathbb{R}^{N\times d_{latent}}$, respectively. The Gaussian Mapper $\mathcal{M}_{G}$ projects the source and noisy target latents into DiT-compatible tokens, augmented with learnable positional embeddings. Specifically, the conditioning and input features are formulated as
\begin{equation}
	\setlength{\abovedisplayskip}{2pt}
	\setlength{\belowdisplayskip}{2pt}
	\begin{aligned}
		\mathbf{h}_{\mathrm{text}} &= \mathcal{M}_{T}\bigl(\mathcal{E}_{T}(c)\bigr),\\
		\mathbf{h}_{\mathrm{src}} &= \mathcal{M}_{G}(\mathbf{z}_{\mathrm{src}}),\quad
		\mathbf{h}_{t} = \mathcal{M}_{G}(\mathbf{z}_{t}),
	\end{aligned}
\end{equation}
where $\mathbf{z}_{t}$ denotes the noise-perturbed target latent at flow time $t$. The resulting text and 3D latent tokens are jointly processed by the DiT, allowing the model to capture the editing instruction while conditioning on the underlying 3D scene. For text-to-3D generation, the source-scene branch is simply omitted.

To learn the native 3D latent distribution, we adopt a flow-matching objective. For each target latent $\mathbf{z}_{\mathrm{tgt}}$, we sample Gaussian noise $\boldsymbol{\epsilon}\sim\mathcal{N}(\mathbf{0},\mathbf{I})$ and a time step $t\sim\mathcal{U}(0,1)$, and construct a linear interpolation between noise and the target latent:
\begin{equation}
	\setlength{\abovedisplayskip}{2pt}
	\setlength{\belowdisplayskip}{2pt}
	\mathbf{z}_{t}=(1-t)\boldsymbol{\epsilon}+t\mathbf{z}_{\mathrm{tgt}},\qquad
	\mathbf{u}_{t}=\mathbf{z}_{\mathrm{tgt}}-\boldsymbol{\epsilon},
\end{equation}
where $\mathbf{u}_{t}$ denotes the target velocity field. The DiT-based predictor $\mathbf{v}_{\psi}$ estimates this velocity in the native 3D latent space through an output projection, supervised by
\begin{equation}
	\setlength{\abovedisplayskip}{2pt}
	\setlength{\belowdisplayskip}{2pt}
	\mathcal{L}_{\mathrm{FM}}=
	\mathbb{E}_{\mathcal{D},\,t,\,\boldsymbol{\epsilon}}
	\left[
	\left\|
	\mathbf{v}_{\psi}(\mathbf{h}_{t},t,\mathbf{h}_{\mathrm{text}},\mathbf{h}_{\mathrm{src}})
	-\mathbf{u}_{t}
	\right\|_{2}^{2}
	\right],
\end{equation}
where $\mathcal{D}$ denotes the distribution of training examples, and $\mathbf{h}_{\mathrm{src}}$ is omitted for text-to-3D samples. At inference, the learned velocity field is integrated from Gaussian noise to obtain the predicted target latent, which is directly decoded by NaviVAE into a 3D Gaussian representation, without requiring intermediate image or video generation.

\noindent\textbf{Training Schemes.}
To progressively adapt the pre-trained generative prior to native 3D scene modeling and editing, we devise a four-stage training strategy, as shown in Fig.~\ref{figure3}.

\textit{Stage 1: Mapper Adaptation.} We first establish an initial correspondence between the native 3D latent space and the feature space of the pre-trained generative model using text-to-3D data. Specifically, we construct text-3D alignment pairs by prompting Qwen3.5~\cite{qwen3.5} to generate comprehensive descriptions for sampled views \cite{ling2024dl3dv,zhou2018stereo}, with each description typically exceeding 200 words. These fine-grained descriptions capture rich scene semantics and object-level details, providing informative supervision for cross-modal alignment. We freeze the DiT, text-side modules, and NaviVAE, optimizing only the Gaussian Mapper.

\textit{Stage 2: Modality Alignment.} Building upon the adapted Gaussian Mapper, we unfreeze the DiT and Text Mapper and jointly optimize them on the text-to-3D task. This stage adapts the generative backbone to the distribution of native 3D latents while establishing effective semantic conditioning from textual representations.

\textit{Stage 3: Joint Generation and Editing.}
We then incorporate text-guided 3D-to-3D editing pairs from NaviEdit-1M, introduced in the following section, alongside the text-to-3D training data.
We jointly optimize the DiT, Text Mapper, and Gaussian Mapper under the same objective, while keeping NaviVAE and the pre-trained text encoder frozen.
This joint training strategy not only stabilizes optimization but also enhances editing accuracy and generalization by preserving the fine-grained semantic alignment between textual representations and native 3D latents.

\begin{figure*}[t]
	\begin{center}
		\includegraphics[width=\linewidth]{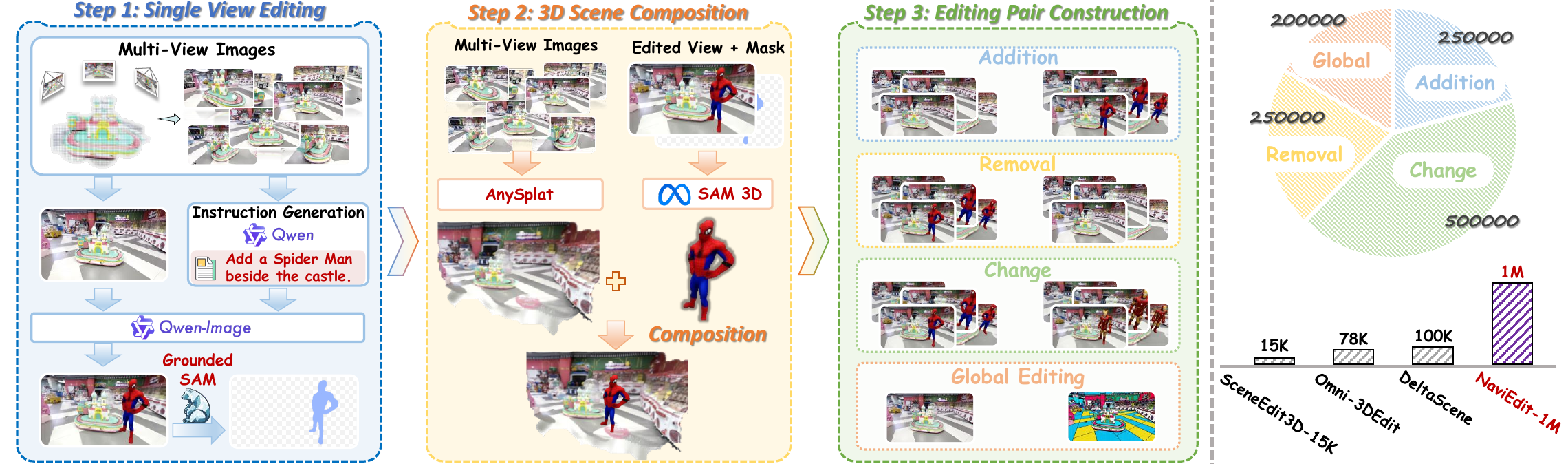}
	\end{center}
	\vspace{-12pt}
	\caption{\textbf{NaviEdit-1M Dataset Construction Pipeline and Statistics.}
		\textbf{Left:} Our three-step pipeline comprises (1) single-view editing and segmentation, (2) 3D reconstruction and composition, and (3) editing pair construction.
		\textbf{Right:} NaviEdit-1M contains 1M multi-view editing samples and an additional 200K single-view Global editing samples, substantially surpassing existing 3D editing datasets in scale.}
	\label{figure4}
	\vspace{-10pt}
\end{figure*}

\textit{Stage 4: Reinforcement Learning.} To further improve instruction following and perceptual editing quality beyond supervised training, we perform online reinforcement learning. Specifically, we randomly sample multi-view scenes \cite{ling2024dl3dv,zhou2018stereo}, and employ Qwen3.5~\cite{qwen3.5} to generate realistic, scene-grounded editing instructions. For each rollout, NaviCraft generates an edited 3D Gaussian scene conditioned on the source views and instruction, which is rendered at the corresponding viewpoints. We feed each original view, its rendered edited counterpart, and the editing instruction into the image reward model EditScore~\cite{luo2026editscore}. The per-view scores are averaged to obtain the rollout-level reward of the edited 3D scene:
\begin{equation}
	\setlength{\abovedisplayskip}{2pt}
	\setlength{\belowdisplayskip}{2pt}
	R =
	\frac{1}{V_R}
	\sum_{v=1}^{V_R}
	\operatorname{EditScore}
	\left(
	I_v^{\mathrm{src}},
	\hat{I}_v^{\mathrm{edit}},
	c
	\right).
\end{equation}
We then optimize the DiT policy using Flow-GRPO~\cite{liu2026flow}.

\subsection{NaviEdit-1M Dataset}
Existing 3D editing datasets either suffer from cross-view inconsistency caused by independent view editing \cite{zhu2026vggt,chen2026omni} or are difficult to scale due to high construction costs \cite{zhu2026jointedit3d}, hindering large-scale 3D editing model training. To bridge this gap and facilitate the training of NaviCraft, we construct NaviEdit-1M, a meticulously crafted dataset comprising 1M multi-view consistent editing samples. The diagram of the pipeline is depicted in Fig. \ref{figure4}.


\noindent\textbf{Data Construction Pipeline.} We develop a scalable and automated data construction pipeline that leverages raw multi-view observations to generate large-scale, high-quality, and cross-view consistent editing pairs. Specifically, we adopt DL3DV~\cite{ling2024dl3dv} and RealEstate10K~\cite{zhou2018stereo} as source multi-view pools, covering diverse real-world scenes, objects, and capture conditions. 

\noindent\textbf{Step 1:} Given a scene, we randomly sample 2--16 views and designate one of them as the anchor view. Qwen3.5-122B-A10B~\cite{qwen3.5} is then prompted to generate an appropriate \textit{Object Addition} instruction from the sampled views, which is then executed on the anchor view using Qwen-Image-Edit~\cite{wu2025qwen} and FLUX.1 Kontext~\cite{batifol2025flux}. Wherein, Grounded-SAM~\cite{ren2024grounded} is employed to segment the edited object. 

\noindent\textbf{Step 2:} With the sampled multi-view images and the edited anchor view, we utilize AnySplat~\cite{jiang2025anysplat} and SAM 3D~\cite{chen2026sam} to reconstruct the original 3D scene and the added object, respectively. The two are then composited in 3D space and re-rendered from the original camera poses, yielding edited views with consistent appearance and geometry. 

\noindent\textbf{Step 3:} We construct four types of editing pairs: \textit{Addition}, \textit{Removal}, \textit{Change}, and \textit{Global}. \textit{Addition} samples are obtained directly from Steps 1--2, while \textit{Removal} samples are created by reversing the corresponding addition pairs and rewriting the instructions.
\textit{Change} pairs are formed by composing the original scene with the object before and after modification, respectively, and rendering the two resulting scenes. \textit{Global} editing, in contrast, requires only single-view pairs, since NaviVAE maps both single- and multi-view observations into a shared native 3D latent space, allowing global transformations learned from single-view supervision to naturally generalize to multi-view inputs.

Finally, all editing samples are quality-filtered using Qwen3.5-122B-A10B \cite{qwen3.5}, and we retain only those with faithful semantics and visually coherent edits.

\noindent\textbf{Dataset Statistics and Benchmark.}
\textit{Addition}, \textit{Removal}, and \textit{Change} collectively constitute 1M multi-view editing samples, comprising $\sim$9M viewpoints, while an additional 200K single-view samples support \textit{Global} editing. Compared with existing 3D editing datasets~\cite{zhu2026jointedit3d,zhu2026vggt,chen2026omni}, NaviEdit-1M is the first to scale 3D editing data to million-level, approximately $10\times$ larger than existing counterparts.
Moreover, we introduce NaviEdit-Bench, comprising 200 multi-view scenes entirely disjoint from training scenes, each paired with manually annotated editing instructions, alongside a GPT-6-based evaluation protocol \cite{openai2026sol} for systematically assessing scalable 3D editing models.

\vspace{-4pt}
\section{Experiments}

\begin{table*}[t!]
	\centering
	\caption{Quantitative comparison results on our proposed NaviEdit-Bench. IF, VS, and PRL denote instruction following, visual score, and photometric reprojection loss \cite{godard2019digging}, respectively. Mean human ratings on a 1--10 scale are also reported to provide complementary perceptual evaluation. $^{\ast}$ denotes per-view editing followed by 3D reconstruction \cite{jiang2025anysplat}, while $^{\dagger}$ denotes models fine-tuned on NaviEdit-1M.}
	\setlength{\tabcolsep}{1.5mm}
	\footnotesize
	\vspace{-4pt}
	\begin{tabular}{l|ccc|ccc|ccc|ccc|cccc}
		\toprule[1pt]
		\multirow{2}{*}{\textbf{Method}} & \multicolumn{3}{c|}{Addition} & \multicolumn{3}{c|}{Removal} & \multicolumn{3}{c|}{Change} & \multicolumn{3}{c|}{Global} & \multicolumn{4}{c}{Average}\\
		& IF$\uparrow$ & VS$\uparrow$ & PRL$\downarrow$ & IF$\uparrow$ & VS$\uparrow$ & PRL$\downarrow$ & IF$\uparrow$ & VS$\uparrow$ & PRL$\downarrow$ & IF$\uparrow$ & VS$\uparrow$ & PRL$\downarrow$ & IF$\uparrow$ & VS$\uparrow$ & PRL$\downarrow$ & Human$\uparrow$\\
		\midrule
		GaussianGrouping \cite{ye2024gaussian} & - & - & - & - & 1.35 & \underline{0.172} & - & - & - & - & - & - & - & - & - & - \\
		GScream \cite{wang2024learning} & - & - & - & - & 2.15 & 0.247 & - & - & - & - & - & - & - & - & - & - \\
		Aurafusion360 \cite{wu2025aurafusion360} & - & - & - & - & 3.75 & 0.272 & - & - & - & - & - & - & - & - & - & - \\
		MVInpainter \cite{cao2024mvinpainter} & 1.43 & 3.30 & 0.508 & 2.70 & 4.70 & 0.383 & 3.25 & 5.18 & 0.367 & - & - & - & - & - & - & - \\
		\midrule
		GaussianEditor \cite{chen2024gaussianeditor} & 0.90 & 1.68 & 0.708 & 3.65 & 1.30 & 0.432 & 1.25 & 4.98 & 0.350 & 3.50 & 2.25 & 0.686 & 2.11 & 3.04 & 0.505 & 2.8 \\
		Gaussctrl \cite{wu2024gaussctrl} & 1.45 & 3.24 & 0.278 & 0.58 & 4.38 & 0.194 & 2.50 & 4.54 & 0.257 & 4.15 & 4.26 & 0.232 & 2.24 & 4.19 & \underline{0.244} & 3.2 \\
		ProEdit \cite{chen2024proedit}& 1.80 & 3.80 & 0.330& 1.50 & 4.20 & 0.310
		& 3.20 & 4.60 & 0.250& 4.20 & 3.80 & 0.340& 2.78 & 4.20 & 0.296& 2.9\\
		DGE \cite{chen2024dge} & 2.05 & 2.45 & 0.335 & 1.95 & 2.35 & 0.274 & 2.03 & 2.73 & 0.324 & 4.68 & 3.18 & \underline{0.216} & 2.55 & 2.69 & 0.295 & 2.1 \\
		VcEdit \cite{wang2024view} & 1.33 & 4.80 & 0.489 & 0.23 & 5.18 & 0.187 & 4.71 & 5.43 & 0.238 & 5.60 & 4.26 & 0.501 & 3.32 & 5.02 & 0.331 & 5.1 \\
		EditSplat \cite{lee2025editsplat} & 2.00 & 4.50 & 0.324 & 1.00 & 5.25 & 0.212 & 2.55 & 4.55 & 0.247 & \underline{6.13} & \underline{4.75} & 0.237 & 2.85 & 4.72 & 0.254 & 4.7 \\
		ViP3DE \cite{chen2026fast} & 1.75 & 1.70 & 0.357 & 2.08 & 5.23 & 0.222 & 3.74 & 5.41 & 0.243 & 4.23 & 2.45 & 0.351 & 3.11 & 4.04 & 0.283 & 4.4 \\
		\midrule
		InstructPix2Pix$^{\ast}$ \cite{brooks2023instructpix2pix} & 1.38 & 1.90 & 0.449 & 1.30 & 3.00 & 0.509 & 3.40 & 3.44 & 0.347 & 5.60 & 4.37 & 0.344 & 3.02 & 3.23 & 0.399 & 1.8 \\
		Qwen-Image-Edit$^{\ast}$ \cite{wu2025qwen}  & 1.80 & 3.00 & 0.425
		& 1.80 & 4.25 & 0.475	& 3.80 & 4.75 & 0.340& 5.75 & 4.32 & 0.305
		& 3.39 & 4.21 & 0.377& 4.2 \\
		Edit3r \cite{liu2025edit3r} & 2.48 & 3.80 & 0.482 & 1.78 & 3.10 & 0.527 & 3.91 & 3.56 & 0.380 & 5.60 & 4.73 & 0.321 & 3.54 & 3.75 & 0.418 & 3.3 \\
		Omni-3DEdit \cite{chen2026omni} & 6.18 & 5.25 & 0.313 & 3.40 & 5.38 & 0.330 & 5.84 & 5.21 & 0.275 & 4.72 & 4.28 & 0.469 & 5.20 & 5.07 & 0.332 & 6.6 \\
		Omni-3DEdit-FT$^{\dagger}$ \cite{chen2026omni} & \underline{6.50} & \underline{5.65} & \underline{0.275}
		& \underline{5.45} & \underline{5.80} & 0.255& \underline{6.25} & \underline{5.65} & \underline{0.235}& 5.25 & 4.74 & 0.405
	    & \underline{5.94} & \underline{5.50} & 0.281	& \underline{7.2}\\
		\midrule
		\textbf{NaviCraft (Ours)} & \cellcolor{blue!10}\textbf{7.03} & \cellcolor{blue!10}\textbf{6.13} & \cellcolor{blue!10}\textbf{0.138} & \cellcolor{blue!10}\textbf{7.90} & \cellcolor{blue!10}\textbf{6.90} & \cellcolor{blue!10}\textbf{0.098} & \cellcolor{blue!10}\textbf{7.65} & \cellcolor{blue!10}\textbf{6.58} & \cellcolor{blue!10}\textbf{0.127} & \cellcolor{blue!10}\textbf{6.75} & \cellcolor{blue!10}\textbf{5.30} & \cellcolor{blue!10}\textbf{0.131} & \cellcolor{blue!10}\textbf{7.40} & \cellcolor{blue!10}\textbf{6.30} & \cellcolor{blue!10}\textbf{0.124} & \cellcolor{blue!10}\textbf{9.3} \\
		\bottomrule[1pt]
	\end{tabular}
	\label{table1}
	\vspace{-7pt}
\end{table*}

\subsection{Implementation Details}
\noindent\textbf{NaviVAE.} We train NaviVAE on DL3DV~\cite{ling2024dl3dv} and RealEstate10K~\cite{zhou2018stereo}. We employ $N=2048$ learnable tokens, each of which is decoded into $M=64$ 3D Gaussians. During training, we randomly sample 1--16 context views and 4 target views for supervision. We adopt a progressive training strategy, first training for 100K steps at $224\times224$ resolution with a batch size of 32, followed by another 100K steps at $448\times448$ resolution with a batch size of 16. Both stages are distributed across 16 NVIDIA A100 GPUs. We use AdamW with an initial learning rate of $1\times10^{-4}$.

\noindent\textbf{NaviCraft.}  We initialize NaviCraft from a pre-trained FLUX.2-Klein 9B model~\cite{flux-2-2025}, while the Gaussian Mapper is initialized from scratch. We train the model with a batch size of 128 across 64 GPUs using AdamW with an initial learning rate of $1\times10^{-4}$. BF16 mixed precision and gradient checkpointing are adopted to reduce memory consumption. Stages 1, 2, and 3 are trained for 10K, 30K, and 30K steps, respectively. Stage 4 is trained for 2K steps with a reduced learning rate of $1\times10^{-6}$, using 8 rollouts per editing instruction to estimate group-relative advantages.

\subsection{Comparisons with State-of-the-Arts }

\noindent\textbf{Comparisons on NaviEdit-Bench.} 
To rigorously evaluate the effectiveness of NaviCraft, we conduct a comprehensive comparison against state-of-the-art 3D editing methods, as summarized in Tab.~\ref{table1}. It is observed that NaviCraft consistently achieves the best performance across all tasks and evaluation metrics. On average, NaviCraft achieves an IF of 7.40 and a VS of 6.30, substantially outperforming Omni-3DEdit-FT by 1.46 and 0.80 points, respectively. Notably, NaviCraft also reduces PRL to 0.124, a 49.2\% reduction over the best baseline of 0.244.
In contrast to existing methods, NaviCraft directly manipulates 3D scenes in the native 3D latent space, thereby significantly improving cross-view appearance consistency and geometric coherence. Furthermore, learning interactions between 3D representations and textual semantics within this space enables more faithful instruction following and more precise scene edits. By eliminating intermediate modalities and their associated processing, NaviCraft also avoids the suboptimal results they may introduce, further enhancing visual quality.

\begin{figure*}[t]
	\begin{center}
		\includegraphics[width=\linewidth]{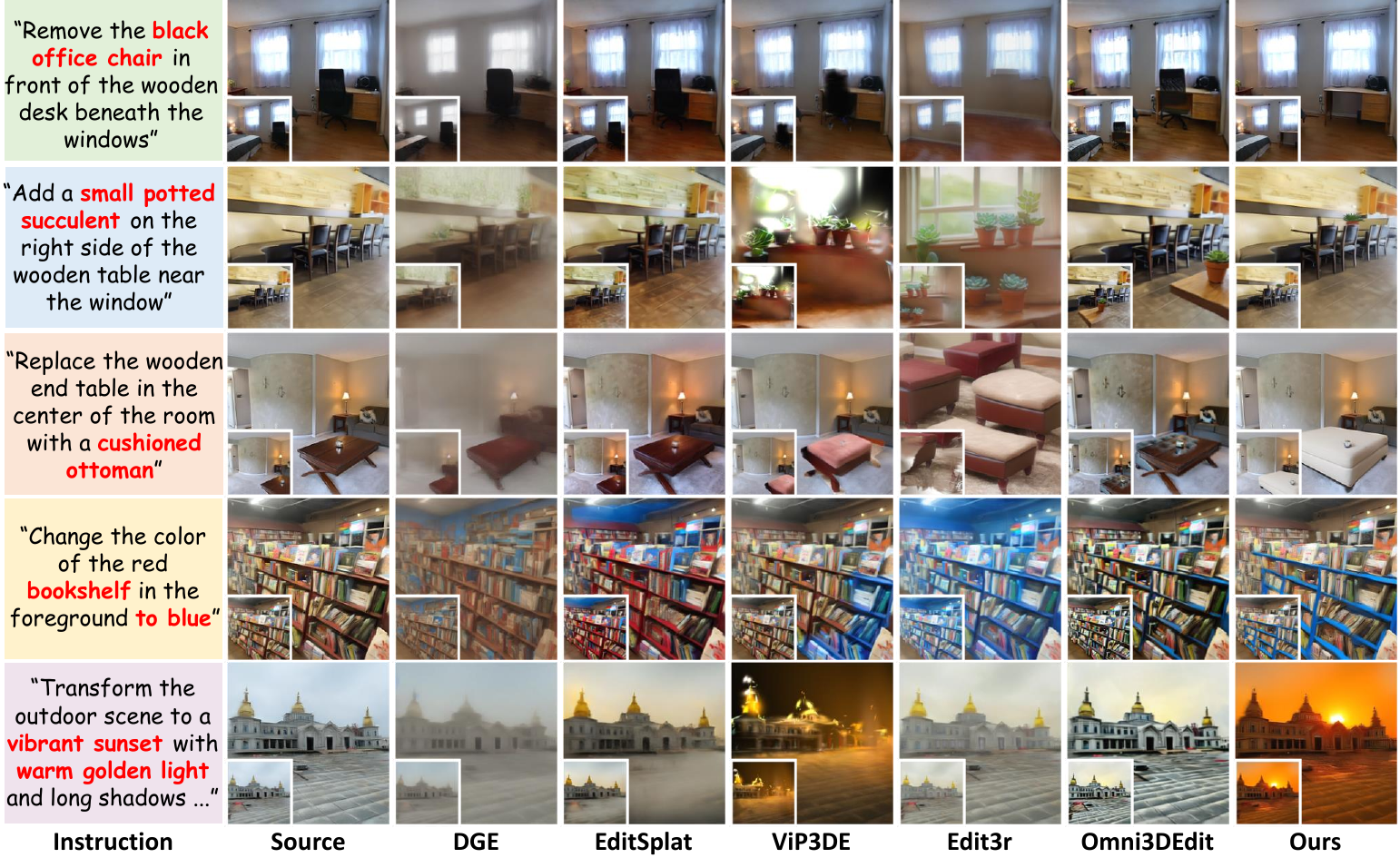}
	\end{center}
	\vspace{-18pt}
	\caption{Qualitative comparisons on our proposed NaviEdit-Bench. NaviCraft consistently produces more faithful and coherent edits while better preserving scene geometry and cross-view consistency. \textbf{Best viewed at screen!}}
	\label{figure5}
	\vspace{-10pt}
\end{figure*}

We also demonstrate visual comparisons in Fig. \ref{figure5}. As suggested, NaviCraft executes user instructions more faithfully and produces visually coherent results, while better preserving the underlying scene geometry and cross-view appearance consistency.
In contrast, existing methods often produce blurred or incomplete results, fail to accurately modify the specified objects or regions, or introduce unintended changes to unrelated content, resulting in less coherent edits.
More results on existing benchmarks and video demonstrations are provided in the Suppl.

\begin{table}[h!]
	\centering
	\vspace{-7pt}
	\caption{Comparisons with existing 3D representation models. }
	\setlength{\tabcolsep}{3.4mm}
	\footnotesize
	\vspace{-7pt}
	\begin{tabular}{l|ccc}
		\toprule[1pt]
		Method & IF$\uparrow$ & VS$\uparrow$ & PRL$\downarrow$\\
		\midrule
		NaviCraft with 3DRAE \cite{wei2026any} &5.79&5.14&0.195\\
		NaviCraft with 3D-URAE \cite{gao2026oneworld} &6.22&5.78&0.337\\
		NaviCraft with GAE \cite{lu2026gae}&6.15&5.52&0.324\\
		\midrule
		\textbf{NaviCraft with NaviVAE (Ours)} & \cellcolor{blue!10}\textbf{7.40} &\cellcolor{blue!10}\textbf{6.30} &\cellcolor{blue!10}\textbf{0.124}\\
		
		\bottomrule[1pt]
	\end{tabular}
	\label{table2}
	\vspace{-9pt}
\end{table}

 \noindent\textbf{Comparisons with 3D Representation Models.} We further compare NaviVAE with existing 3D representation models. 3DRAE \cite{wei2026any} employs a high-dimensional latent space, making it difficult to establish effective alignment between sparse textual conditions and fine-grained 3D representations, thereby limiting instruction fidelity. Moreover, its representation lacks a straightforward decoding pathway to explicit 3D scenes, restricting its applicability to practical scene editing. In contrast, 3D-URAE \cite{gao2026oneworld} and GAE \cite{lu2026gae} primarily operate on multi-view representations rather than a native 3D latent space, requiring edits to be coordinated across view-dependent features and potentially introducing cross-view inconsistencies. By comparison, NaviVAE provides a compact native 3D latent space that can be directly decoded into 3D Gaussians. Its semantic feature-rendering supervision further enriches the latent representation with spatially grounded semantic information, facilitating more accurate and coherent instruction-guided editing.

\subsection{Ablation Studies}
We conduct ablation studies to investigate the contributions of native 3D latent representation and semantic supervision, with the results reported in Table~\ref{table3} and discussed below.
\begin{table}[h!]
	\centering
	\caption{Ablation study on NaviEdit-Bench. }
	\setlength{\tabcolsep}{4.2mm}
	\footnotesize
	\vspace{-7pt}
	\begin{tabular}{l|ccc}
		\toprule[1pt]
		Method & IF$\uparrow$ & VS$\uparrow$ & PRL$\downarrow$\\
		\midrule
			Multi-view VAE Latent&6.24&5.28&0.325\\
		NaviVAE w/o Semantic Sup.&6.92&6.11&0.142\\
	
		\midrule
		\textbf{NaviCraft (Ours)} & \cellcolor{blue!10}\textbf{7.40} &\cellcolor{blue!10}\textbf{6.30} &\cellcolor{blue!10}\textbf{0.124}\\
		
		\bottomrule[1pt]
	\end{tabular}
	\label{table3}
	\vspace{-12pt}
\end{table}

\begin{figure}[!h]
 		\vspace{-5pt}
 	\begin{center}
 		\includegraphics[width=\linewidth]{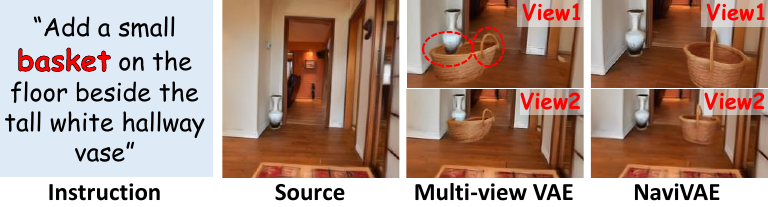}
 	\end{center}
 	\vspace{-18pt}
 	\caption{Visual comparison of Multi-view VAE and NaviVAE.}
 	\label{figure7}
 	\vspace{-10pt}
 \end{figure}

 \noindent\textbf{Effect of Native 3D Latent Representation.}
  As illustrated in Fig.~\ref{figure7}, the multi-view VAE (i.e., pixel-aligned encoder–decoder) produces view-dependent editing results, leading to spatial misalignment and geometric interference across viewpoints. In contrast, NaviVAE consolidates multi-views into a unified native 3D representation, enabling more  coherent scene modifications.
 
\begin{figure}[!h]
		\vspace{-5pt}
	\begin{center}
		\includegraphics[width=\linewidth]{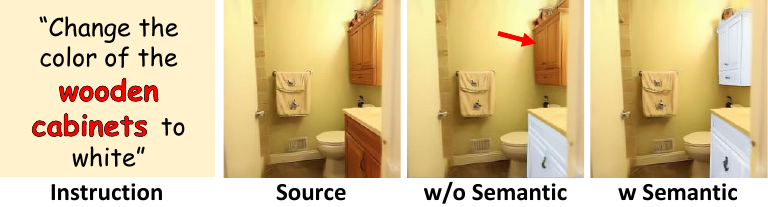}
	\end{center}
	\vspace{-18pt}
	\caption{Visual comparison with or without semantic distillation.}
	\label{figure6}
	\vspace{-14pt}
\end{figure}

\noindent\textbf{Effect of Semantic Supervision.}
As illustrated in Fig.~\ref{figure6}, without semantic supervision, the model modifies only the lower wooden cabinet, leaving the upper cabinet unchanged. In contrast, semantic supervision enables the model to accurately identify both target cabinets and consistently recolor them white as instructed.

\vspace{-3pt}
\section{Concluding Remarks}
\vspace{-3pt}
In this work, we present NaviCraft, a native 3D scene editing framework that enables coherent and generalizable scene manipulation directly in a unified native 3D latent space. In contrast to existing paradigms that rely on intermediate images, videos, or multi-view latents, NaviCraft models text-guided scene transformations within the underlying 3D representation, circumventing the cross-view inconsistencies inherent in view-wise operations. To facilitate large-scale training and systematic evaluation, we further construct NaviEdit-1M, comprising 1M multi-view-consistent editing samples, alongside the dedicated NaviEdit-Bench. Extensive experiments demonstrate the effectiveness of NaviCraft in achieving precise, coherent, and generalizable 3D scene editing. We expect this work to provide new insights into native 3D editing and inspire future research on this Gordian knot.

{
    \small
    \bibliographystyle{ieeenat_fullname}
    \bibliography{main}
}


\end{document}